\documentclass[11pt]{article}

\usepackage[preprint]{acl}
\usepackage{times}
\usepackage{latexsym}
\usepackage[T1]{fontenc}
\usepackage[utf8]{inputenc}
\usepackage{microtype}
\usepackage{inconsolata}
\usepackage{graphicx}
\usepackage{amsmath,amssymb}
\usepackage{booktabs}
\usepackage{multirow}
\usepackage{colortbl}
\usepackage{tabularx}
\usepackage{array}
\usepackage{algorithm}
\usepackage{algpseudocode}
\usepackage[most]{tcolorbox}
\newtcolorbox{gevolprompt}[1]{
  enhanced, breakable, width=\linewidth,
  colback=gray!5, colframe=black!65,
  coltitle=white, colbacktitle=black!75,
  title={#1}, fonttitle=\bfseries\small, fontupper=\small,
  boxrule=0.5pt, arc=2pt,
  left=7pt, right=7pt, top=7pt, bottom=7pt,
  before skip=7pt, after skip=7pt, before upper=\raggedright
}
\title{GEvol: Graph-Guided Benchmark Evolution for Terminal Agents}
\author{
  \textbf{Zhenbang Du\textsuperscript{1}\quad Kejing Xia\textsuperscript{1}\quad Junyu Zhang\textsuperscript{2}\quad Shenglong Yao\textsuperscript{1}} \\
  \textbf{Zhiyi Shi\textsuperscript{3}\quad Zhiwei Zheng\textsuperscript{2}\quad Jun Luo\textsuperscript{4}\quad Xiangchi Yuan\textsuperscript{1}} \\
  \textbf{Dachuan Shi\textsuperscript{1}\quad Qirui Jin\textsuperscript{1}\quad Wenke Lee\textsuperscript{1}} \\[0.35em]
  \normalsize \textsuperscript{1}Georgia Institute of Technology\qquad \textsuperscript{2}University of Pennsylvania \\
  \normalsize \textsuperscript{3}University of Illinois Urbana-Champaign\qquad \textsuperscript{4}The Ohio State University
}

\hypersetup{
  pdftitle={GEvol: Graph-Guided Benchmark Evolution for Terminal Agents},
  pdfauthor={Zhenbang Du, Kejing Xia, Junyu Zhang, Shenglong Yao, Zhiyi Shi, Zhiwei Zheng, Jun Luo, Xiangchi Yuan, Dachuan Shi, Qirui Jin, Wenke Lee}
}

\begin{document}
\maketitle

\begin{abstract}
As terminal agents become increasingly capable, fixed benchmarks may become less effective at distinguishing their performance. Evolving existing tasks introduces new challenges while preserving their original goals and verifiers. However, task complexity depends not only on the requirements introduced, but also on how they are connected through shared resources, operations, and states. Existing evolution methods provide limited guidance for using these dependencies when combining edits. To address this, we propose \textbf{GEvol}, a graph-guided framework for executable task evolution. GEvol constructs grounded task graphs from public task materials to capture dependencies among resources, operations, states, and goals, while a transformation library provides executable edits. By tracing the downstream effects of candidate edits and the dependencies of new requirements, GEvol identifies shared resources and operations to guide edit composition. Selected plans are compiled into consistent task instructions, environment changes, and executable checks. Each evolved task is validated by checking whether a separate constructor can produce a solution that passes both the original and added checks. An independent feedback agent then attempts the validated task, providing execution feedback to guide additional refinement. Experiments on Terminal-Bench 1.0 and 2.1 demonstrate that GEvol generates more challenging executable tasks than existing evolution methods.
Our project page is available at \mbox{\url{https://zhenbangdu.github.io/gevol/}}.
\end{abstract}

\section{Introduction}\label{sec:intro}

\begin{figure}[t]
\centering
\includegraphics[width=\columnwidth]{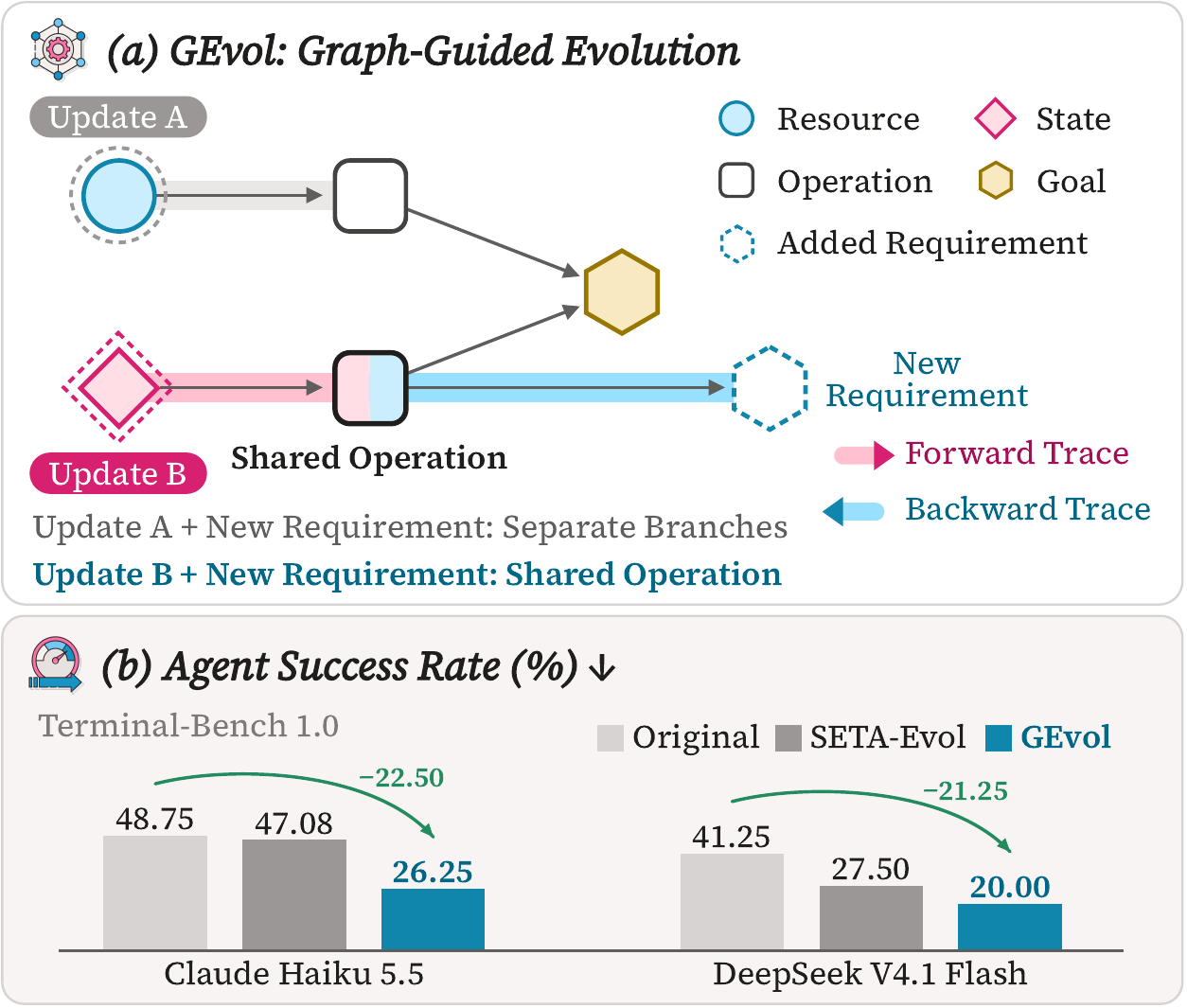}
\caption{\textbf{Graph-guided benchmark evolution.}
(a) GEvol analyzes how candidate edits affect task dependencies to guide their composition. Edits may affect separate execution branches or share operations required by new requirements.
(b) Agent success rates on Terminal-Bench 1.0. GEvol achieves larger reductions in agent success.}
\label{fig:teaser}
\end{figure}

Terminal agents operate in command-line environments, where they inspect and modify files, run programs, and manage system resources. Benchmarks such as Terminal-Bench, AgentBench, and SWE-bench evaluate these abilities through interactive tasks and executable checks \citep{terminalbench,agentbench,swebench}. As agent systems continue to improve, fixed benchmarks may become less effective at distinguishing increasingly capable agents, motivating the need for more challenging tasks \citep{xu2026deepseek,team2026kimi,yang2025qwen3}. Evolving existing benchmarks offers a promising way to introduce new challenges by modifying task environments and dependencies while preserving the original goals and verifiers.

Recent work has explored dynamic benchmark construction and instruction evolution \citep{xu2024wizardlm,wang2025benchmark}, as well as skill-based task synthesis and environment evolution \citep{skillsynth,cheng2026terminal,shen2026seta,wu2026envs,fan2026environment}. These approaches can introduce challenging requirements, but task complexity also depends on how these requirements are connected through shared resources, operations, and states. For example, one edit may modify a resource that another edit relies on, changing how the two requirements must be satisfied together. However, existing approaches provide limited explicit guidance for identifying such dependencies when combining multiple edits to the same executable task. Without this guidance, an author agent must infer how edits affect one another directly from task descriptions and environments, which can be difficult when these effects span multiple operations or intermediate states. This motivates explicitly modeling task dependencies to guide edit composition.

To guide edit composition, we need to understand how changes introduced by one edit propagate through the task and affect the resources or operations required by another. A grounded task graph captures the dependencies among resources, operations, states, and goals. For each candidate composition, tracing forward from modified resources and states reveals their downstream effects, while tracing backward from added requirements identifies the resources and operations they depend on. The intersections of these paths reveal shared dependencies through which one edit may affect another. This provides explicit structural guidance for comparing edit combinations, rather than considering each edit in isolation, as illustrated in Figure~\ref{fig:teaser}.

Building on this insight, we propose \textbf{GEvol}, a graph-guided framework for executable task evolution. We first construct a grounded task graph from public task materials, capturing the relationships among resources, operations, states, and goals. A transformation library provides executable edits and their compatible combinations. Using the task graph, we identify shared dependencies and alternative compositions to guide an author agent in selecting combinations that may introduce interacting task requirements. Each selected plan is then compiled into consistent task instructions, environment changes, and checks for the new requirements, while preserving the original goal and verifier. A separate constructor attempts to solve the evolved task, and its submission must pass both the original verifier and the new checks. We further incorporate feedback from an independent feedback agent, which attempts the evolved task and guides one additional round of refinement. Experiment results on Terminal-Bench 1.0 and 2.1 demonstrate that GEvol generates more challenging executable tasks than existing evolution methods.

Our contributions are summarized as follows:
\begin{itemize}
    \item We propose \textbf{GEvol}, a graph-guided framework that models task dependencies and traces how candidate edits affect shared resources and operations. This structural information guides the author agent to select and combine edits with connected effects.

    \item We develop executable transformations that turn graph-guided edit combinations into consistent task instructions, environment changes, and added checks while preserving the original goals and verifiers.

    \item We incorporate joint validation and independent execution feedback to ensure that evolved tasks satisfy both original and added requirements and guide further refinement.

  \item We evaluate GEvol on Terminal-Bench 1.0 and 2.1, showing substantial reductions in agent success and demonstrating the benefits of graph guidance, execution feedback, and task dependencies.
\end{itemize}

\section{Related Work}\label{sec:related}

\paragraph{Agent Evaluation.}
Existing benchmarks evaluate agents across software repositories, terminal environments, web workflows, and tool-use tasks \citep{boisvert2024workarena++,trivedi2024appworld,agentbench,swebench,lu2025toolsandbox,terminalbench,jin2026chainswe}. These benchmarks assess agent performance through task outcomes, executable checks, and observable environment states. Recent work further examines intermediate progress and agent reliability across repeated trials \citep{li2026long,gupta2026reliabilitybench,rabanser2026towards}. However, these benchmarks rely on fixed task sets, which may become less effective at distinguishing increasingly capable agents. GEvol addresses this limitation by evolving existing executable tasks to introduce new challenges while preserving their original goals and verifiers.

\paragraph{Executable Task Construction.}
Recent work has explored constructing executable terminal tasks through environment synthesis, skill-based workflows, and execution-guided generation \citep{endless,skillsynth,cheng2026terminal,lin2026cli,hua2026cli,shi2026facet}. Other approaches further incorporate executable verification and feedback to improve task generation and environment evolution \citep{du2025evosyn,shen2026seta,wu2026envs}. Task-design studies also emphasize the importance of clear requirements that allow alternative valid solutions \citep{bercovich2026makes}. Building on these advances, GEvol evolves existing executable tasks through coordinated changes to their instructions, environments, and checks, ensuring that new requirements can be satisfied alongside the original task goal.

\paragraph{Benchmark Evolution and Edit Composition.}
Prior work has explored instruction and benchmark evolution \citep{kiela2021dynabench,xu2024wizardlm,wang2025benchmark}, adversarial or curriculum-based environments \citep{dennis2020emergent,hu2025agentgen}, and feedback-driven task refinement \citep{trace,benchevolver,fan2026environment}. Structured approaches further use interaction graphs, typed relations among data, tools, and schemas, and cross-workspace dependencies to represent and validate task changes \citep{toolload,proevolve,wu2026terminal}. However, these approaches primarily focus on task generation, environment evolution, or structural consistency, with limited guidance on how multiple edits to the same executable task should be combined. In contrast, GEvol explicitly traces how edits affect the original task's dependencies and uses these relationships to guide their composition, creating more challenging tasks that require agents to handle interacting requirements.

\section{Problem Formulation}\label{sec:formulation}

We study how to evolve existing executable tasks while preserving their original goals. Let a source task be $\tau=(x,E,V_{\mathrm{Native}},b)$, where $x$ denotes the public instruction, $E$ is the initial environment, $V_{\mathrm{Native}}$ is the original verifier, and $b$ denotes the execution resources. A target agent $A$ interacts with the task and produces a final state $z$. We define a task transformation as a sequence of executable edits $\pi=(o_1,\ldots,o_k)$, producing an evolved task $\tau^\pi=F_\pi(\tau)$. These edits modify the actual task conditions, such as input bindings, resource states, or dependencies. Task extraction and authoring use public information. Reference solutions and other private construction materials are accessible during construction and validation, but are not accessible to the author, feedback agent, or target agent.

The evolved task retains the original goal while introducing new requirements. We define its success condition as
\begin{align}
V_{\tau^\pi}(z)
=
V_{\mathrm{Native}}(z)
\land
V_{\mathrm{Added},\pi}(z),
\end{align}
where $V_{\mathrm{Native}}$ evaluates the original goal and $V_{\mathrm{Added},\pi}$ checks the requirements introduced by the transformation. A valid evolved task must have at least one solution that passes both the original verifier and the added checks. The information needed to satisfy the new requirements must be available in the public instructions or environment. Agents are free to choose how to solve the task rather than follow a fixed sequence of commands.

To measure how task evolution affects difficulty, we compare agent success probabilities on the original and evolved tasks. For a target agent $A$ under a fixed resource setting $b$, we define the success probabilities on the original and evolved tasks as
\begin{align}
p_{A,b}(\tau)
=
\Pr\!\left[V_{\mathrm{Native}}(z)=1\mid \tau,A,b\right],
\end{align}

\begin{align}
p_{A,b}(\tau^\pi)
=
\Pr\!\left[V_{\tau^\pi}(z)=1\mid \tau^\pi,A,b\right].
\end{align}
The change in task difficulty is then measured by
\begin{align}
\Delta_{A,b}(\tau,\pi)
=
p_{A,b}(\tau)-p_{A,b}(\tau^\pi).
\end{align}
A positive $\Delta_{A,b}$ indicates lower success on the evolved task for the same agent under matched execution resources. 

\begin{figure*}[t]
\centering
\includegraphics[width=\textwidth]{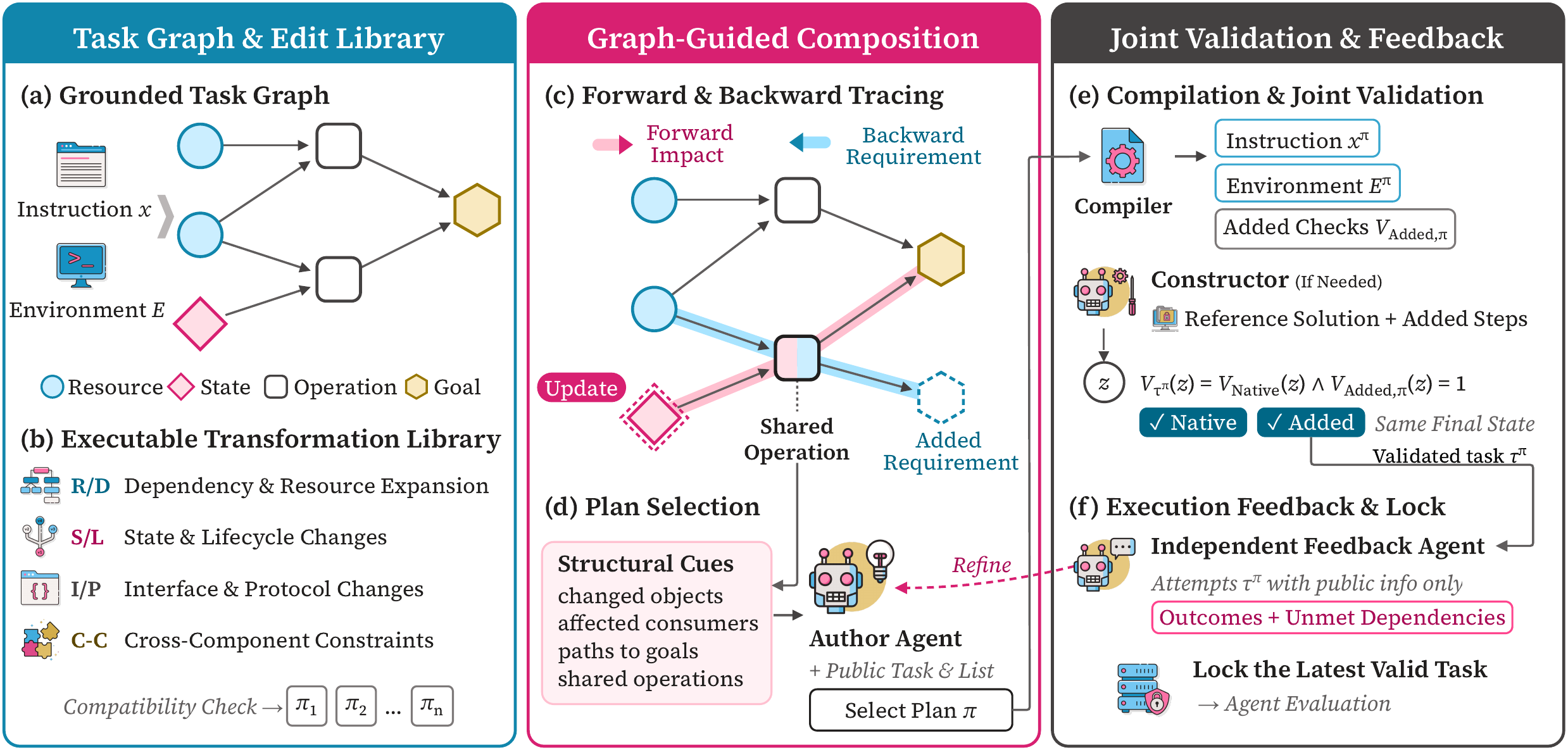}

\caption{\textbf{Overview of GEvol.}
(a--b) A grounded task graph and transformation library provide task dependencies and executable edit plans.
(c--d) Graph analysis traces edit effects and requirement dependencies to guide the selection of edit combinations.
(e) Selected plans are compiled into task instructions, environment changes, and added checks, followed by joint validation of the original and added requirements.
(f) Independent execution feedback guides additional refinement before the latest valid task is locked for evaluation.}

\label{fig:pipeline}
\end{figure*}

\section{Method}\label{sec:method}

Given a source task $\tau$, GEvol uses task dependencies to guide the selection of executable edits $\pi$ and constructs an evolved task $\tau^\pi=F_\pi(\tau)$. We first build a grounded task graph from public task materials and use a transformation library to generate candidate edits and their compatible combinations. Graph-derived information then guides an author agent to select a transformation plan. The selected plan is compiled into an executable task, validated against the original and added requirements, and refined using independent execution feedback. Figure~\ref{fig:pipeline} provides an overview of GEvol.

\subsection{Grounded Task Graph}\label{sec:graph}

We begin by constructing a task graph $G_\tau$ from the public instruction $x$ and task materials available in the initial environment $E$. We identify four types of objects: resources, operations, states, and goals. Resources represent task inputs and artifacts, operations describe how resources are processed or used, states capture relevant conditions and their changes, and goals represent checkable task requirements.

We connect these objects to capture how operations use resources, depend on states, and contribute to task goals. These relationships are grounded in public task information. The resulting graph $G_\tau$ makes task dependencies explicit, providing a basis for analyzing how executable edits may affect different parts of the task. Further details of task graph construction are provided in Appendix~\ref{app:graph_guidance}.

\subsection{Executable Transformation Library}\label{sec:transformation}

Given the grounded task graph $G_\tau$, GEvol uses a transformation library to construct executable edits $o_i$. Each edit specifies a supported change to the task and introduces corresponding requirements. The library organizes these edits into four families:

\begin{itemize}
    \item \textbf{Dependency and Resource Expansion.}
    Changes how resources are obtained, combined, or used by operations, such as assembling a required input from multiple public resources or adding processing steps that depend on the original task outputs.

    \item \textbf{State and Lifecycle Changes.}
     Changes resource states or versions, such as updating a file or releasing a resource after task completion, and affects how later operations use them.

    \item \textbf{Interface and Protocol Changes.}
    Modifies how resources or operations are accessed through public interfaces, data representations, or configuration mappings.

    \item \textbf{Cross-Component Constraints.}
     Adds requirements for compatible settings across different components, such as ensuring that a decoder can read the output of an encoder.
\end{itemize}

The library checks the applicability of each edit and its compatibility with other edits. This produces a candidate list of feasible transformation plans $\pi=(o_1,\ldots,o_k)$, where a plan may contain a single edit or combine edits from different families. Each plan specifies the task changes and corresponding added requirements. While the library determines which combinations are supported, the task graph provides structural information to guide their selection. Examples of executable transformations and their functional checks are provided in Appendix~\ref{app:transform_validation}.

\subsection{Graph-Guided Composition}\label{sec:search-design}

For each candidate transformation $\pi$, GEvol analyzes its proposed changes and added requirements using the task graph $G_\tau$. We trace backward from the added requirements to the resources and operations they depend on, and forward from the resources or states modified by $\pi$ to their downstream operations and goals. Together, these paths reveal where the effects of different edits may meet within the task.

Based on these paths, GEvol derives structural signals showing how candidate edits affect shared resources or operations and how their effects relate to added requirements. For example, two edits may modify different resources but affect the same downstream operation. By making such connections explicit, GEvol helps the author agent compare candidate plans and select combinations with meaningful dependencies.

The author agent receives these structural signals with the public task information and candidate list. It uses this information to select a transformation $\pi$, which contains a single edit or a compatible combination. The selected plan is then applied to the source task through a compiler, producing the evolved task $\tau^\pi=F_\pi(\tau)$.

\begin{table*}[t]
\caption{Success rates (\%, mean $\pm$ SD, three runs) on Terminal-Bench 1.0 and 2.1. Drop = Original $-$ Evolved (percentage points). Green/red denotes positive/non-positive drops.}
\label{tab:main_results}
\centering
\small
\setlength{\tabcolsep}{3.5pt}
\renewcommand{\arraystretch}{1.12}
\newcommand{\mainmetric}[2]{\makebox[2.5em][r]{\ensuremath{#1}}\,\makebox[2.2em][l]{\ensuremath{\scriptstyle\pm #2}}}
\newcommand{\maindrop}[1]{\textcolor[rgb]{0.12,0.38,0.26}{\ensuremath{#1}}}
\newcommand{\nonpositivedrop}[1]{\textcolor[rgb]{0.55,0.16,0.16}{\ensuremath{#1}}}
\begin{tabularx}{\textwidth}{@{}cc
>{\hsize=.8\hsize\linewidth=\hsize\centering\arraybackslash}X
>{\hsize=1.2\hsize\linewidth=\hsize\centering\arraybackslash}Xr<{\hspace{4pt}}
@{}p{12pt}@{}
>{\hsize=.8\hsize\linewidth=\hsize\centering\arraybackslash}X
>{\hsize=1.2\hsize\linewidth=\hsize\centering\arraybackslash}Xr@{}}
\toprule
\multirow{2}{*}{\textbf{Agent Family}} &
\multirow{2}{*}{\shortstack[c]{\textbf{Evolution}\\\textbf{Method}}} &
\multicolumn{3}{c}{\textbf{Terminal-Bench 1.0}} & &
\multicolumn{3}{c}{\textbf{Terminal-Bench 2.1}} \\
\cmidrule(lr){3-5}\cmidrule(lr){7-9}
& & \multicolumn{1}{c}{Original} & \multicolumn{1}{c}{Evolved $\downarrow$} & \multicolumn{1}{c}{Drop $\uparrow$}
& & \multicolumn{1}{c}{Original} & \multicolumn{1}{c}{Evolved $\downarrow$} & \multicolumn{1}{c}{Drop $\uparrow$} \\
\midrule
\multirow{4}{*}{GPT}
& Evol-Instruct & & \mainmetric{47.92}{4.39} & \maindrop{4.17} & & & \mainmetric{55.06}{5.84} & \maindrop{6.37} \\
& SETA-Evol & & \mainmetric{47.50}{3.75} & \maindrop{4.58} & & & \mainmetric{49.44}{2.25} & \maindrop{11.99} \\
& Envs-FORGE & & \mainmetric{42.92}{1.91} & \maindrop{9.17} & & & \mainmetric{56.18}{4.49} & \maindrop{5.24} \\
\rowcolor{black!5}
\cellcolor{white} & \textbf{GEvol (Ours)}
& \multirow{-4}{*}{\mainmetric{52.08}{5.64}}
& \mainmetric{\mathbf{39.58}}{2.60} & \maindrop{\mathbf{12.50}}
& & \multirow{-4}{*}{\mainmetric{61.42}{3.43}}
& \mainmetric{\mathbf{45.32}}{3.24} & \maindrop{\mathbf{16.10}} \\
\addlinespace[2pt]
\cmidrule(lr){1-9}
\addlinespace[1pt]
\multirow{4}{*}{Claude}
& Evol-Instruct & & \mainmetric{48.75}{3.75} & \nonpositivedrop{0.00} & & & \mainmetric{65.17}{1.95} & \maindrop{4.87} \\
& SETA-Evol & & \mainmetric{47.08}{5.05} & \maindrop{1.67} & & & \mainmetric{46.44}{4.68} & \maindrop{23.60} \\
& Envs-FORGE & & \mainmetric{49.17}{3.15} & \nonpositivedrop{-0.42} & & & \mainmetric{56.55}{3.24} & \maindrop{13.48} \\
\rowcolor{black!5}
\cellcolor{white} & \textbf{GEvol (Ours)}
& \multirow{-4}{*}{\mainmetric{48.75}{2.50}}
& \mainmetric{\mathbf{26.25}}{1.25} & \maindrop{\mathbf{22.50}}
& & \multirow{-4}{*}{\mainmetric{70.04}{6.39}}
& \mainmetric{\mathbf{34.46}}{2.83} & \maindrop{\mathbf{35.58}} \\
\addlinespace[2pt]
\cmidrule(lr){1-9}
\addlinespace[1pt]
\multirow{4}{*}{GLM}
& Evol-Instruct & & \mainmetric{27.08}{3.82} & \maindrop{1.67} & & & \mainmetric{42.32}{4.54} & \maindrop{10.49} \\
& SETA-Evol & & \mainmetric{16.25}{3.31} & \maindrop{12.50} & & & \mainmetric{29.96}{2.59} & \maindrop{22.85} \\
& Envs-FORGE & & \mainmetric{28.33}{3.82} & \maindrop{0.42} & & & \mainmetric{36.70}{5.19} & \maindrop{16.10} \\
\rowcolor{black!5}
\cellcolor{white} & \textbf{GEvol (Ours)}
& \multirow{-4}{*}{\mainmetric{28.75}{7.60}}
& \mainmetric{\mathbf{6.25}}{2.17} & \maindrop{\mathbf{22.50}}
& & \multirow{-4}{*}{\mainmetric{52.81}{5.62}}
& \mainmetric{\mathbf{20.60}}{3.24} & \maindrop{\mathbf{32.21}} \\
\addlinespace[2pt]
\cmidrule(lr){1-9}
\addlinespace[1pt]
\multirow{4}{*}{Qwen}
& Evol-Instruct & & \mainmetric{32.50}{3.75} & \maindrop{1.67} & & & \mainmetric{51.69}{4.90} & \maindrop{4.87} \\
& SETA-Evol & & \mainmetric{26.25}{3.75} & \maindrop{7.92} & & & \mainmetric{41.57}{3.37} & \maindrop{14.98} \\
& Envs-FORGE & & \mainmetric{29.58}{2.60} & \maindrop{4.58} & & & \mainmetric{46.07}{4.49} & \maindrop{10.49} \\
\rowcolor{black!5}
\cellcolor{white} & \textbf{GEvol (Ours)}
& \multirow{-4}{*}{\mainmetric{34.17}{3.15}}
& \mainmetric{\mathbf{14.58}}{3.15} & \maindrop{\mathbf{19.58}}
& & \multirow{-4}{*}{\mainmetric{56.55}{3.95}}
& \mainmetric{\mathbf{32.58}}{5.95} & \maindrop{\mathbf{23.97}} \\
\addlinespace[2pt]
\cmidrule(lr){1-9}
\addlinespace[1pt]
\multirow{4}{*}{DeepSeek}
& Evol-Instruct & & \mainmetric{40.42}{2.89} & \maindrop{0.83} & & & \mainmetric{57.30}{5.62} & \nonpositivedrop{-2.62} \\
& SETA-Evol & & \mainmetric{27.50}{3.31} & \maindrop{13.75} & & & \mainmetric{49.06}{2.83} & \maindrop{5.62} \\
& Envs-FORGE & & \mainmetric{32.92}{1.91} & \maindrop{8.33} & & & \mainmetric{48.31}{4.49} & \maindrop{6.37} \\
\rowcolor{black!5}
\cellcolor{white} & \textbf{GEvol (Ours)}
& \multirow{-4}{*}{\mainmetric{41.25}{3.31}}
& \mainmetric{\mathbf{20.00}}{2.17} & \maindrop{\mathbf{21.25}}
& & \multirow{-4}{*}{\mainmetric{54.68}{3.61}}
& \mainmetric{\mathbf{44.57}}{3.24} & \maindrop{\mathbf{10.11}} \\
\bottomrule
\end{tabularx}
\end{table*}

\subsection{Joint Validation and Feedback}\label{sec:validation}

The resulting evolved task is represented as
\begin{align}
    \tau^\pi=(x^\pi,E^\pi,V_{\tau^\pi},b),
\end{align}
where $x^\pi$ and $E^\pi$ denote the updated public instruction and environment, and $V_{\tau^\pi}$ combines the original verifier $V_{\mathrm{Native}}$ with the added checks $V_{\mathrm{Added},\pi}$. The compiler generates these components from the same transformation plan, ensuring that the instructions, environment changes, and checks remain consistent. The original verifier and execution resources $b$ are preserved.

GEvol validates each evolved task by checking whether a single solution satisfies both the original and added requirements. To obtain such a solution, GEvol combines the original reference solution with compiled steps for the added requirements, using a separate constructor agent when additional work is needed. A task is accepted only when both checks pass on the same final state $z$, i.e., $V_{\tau^\pi}(z)=1$. 

After a candidate passes joint validation, an independent feedback agent attempts the evolved task $\tau^\pi$ using only public information. The resulting feedback reports the outcomes of the original and added checks, along with execution issues such as failed operations and unsatisfied dependencies. This feedback helps the author identify potential improvements to the selected composition based on actual task execution.

Using this feedback, the author performs one additional round of task evolution. It may retain the previous plan or select a different legal edit or composition. The revised task undergoes the same construction and validation process. If the new candidate is valid, it replaces the previous task; otherwise, the earlier valid task is retained.

\section{Experiments}\label{sec:experiments}

\subsection{Experimental Setup}

We evaluate GEvol on Terminal-Bench 1.0 (80 tasks) and 2.1 (89 tasks) \citep{terminalbench}. Each evolved task preserves the original goal, verifier, and execution limits.

We compare against three task-evolution baselines. Evol-Instruct \citep{xu2024wizardlm} progressively rewrites task instructions by adding constraints and execution steps. For SETA-Evol \citep{shen2026seta}, we use its difficulty-increase operator to introduce additional constraints, edge cases, and multi-step requirements. Envs-FORGE \citep{wu2026envs} uses success rates on original tasks to guide the selection of difficulty-increasing depth and breadth edits.

All methods use DeepSeek-V4.1-Flash with maximum reasoning effort for task generation and construction \citep{xu2026deepseek1}. We evaluate five target agents: GPT-6 Luna, Claude Haiku 5.5, GLM 5.3 Flash, Qwen 3.8 Flash, and DeepSeek-V4.1-Flash, using the Terminus-2 harness \citep{terminalbench}. 
For source tasks without valid evolved versions, we retain the original tasks.
Original-task success requires passing the original verifier, while evolved-task success requires passing both original and added checks on the same submission. We measure task difficulty by the reduction in agent success under matched evaluation settings, and generation coverage by the fraction of source tasks that yield a valid evolved task. More detailed settings are in Appendices~\ref{app:experimental_settings}  and \ref{app:baselines_ablations}.

\begin{figure*}[t]
\centering
\includegraphics[width=\textwidth]{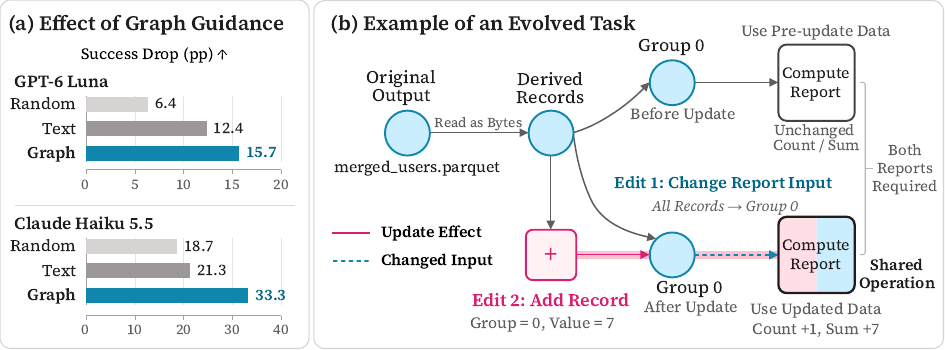}
\caption{\textbf{Effect of graph guidance and example of an evolved task.}
(a) Success drops (Original minus Evolved, in percentage points) for GPT-6 Luna and Claude Haiku 5.5 on all Terminal-Bench 2.1 tasks. We compare Graph, Text, and Random selection.
(b) An evolved example from \emph{multi-source-data-merger} in Terminal-Bench 2.1. A report-input change and a record update affect a shared operation. Both reports are required, using pre-update and updated data, respectively.}
\label{fig:composition-and-graph}
\end{figure*}

\subsection{Main Results}
\label{sec:main_results}

Table~\ref{tab:main_results} compares agent success rates on original and evolved tasks across Terminal-Bench 1.0 and 2.1. We measure task difficulty by the reduction in agent success, reported as Drop in percentage points. Table~\ref{tab:generation_coverage} reports generation coverage, measuring the proportion of source tasks for which each method produces a valid evolved version.

On Terminal-Bench 1.0, GEvol achieves the largest success drops across all five target agents. For GPT-6 Luna, GEvol reduces agent success from 52.08\% to 39.58\%, corresponding to a drop of 12.50 percentage points, compared with 9.17 points for the strongest baseline, Envs-FORGE. The advantage is more pronounced on Claude Haiku 5.5 and GLM 5.3 Flash, where GEvol achieves drops of 22.50 points on both models, compared with 1.67 and 12.50 points for their strongest baselines, respectively. GEvol also achieves drops of 19.58 and 21.25 points on Qwen 3.8 Flash and DeepSeek-V4.1-Flash, exceeding their strongest baselines by 11.67 and 7.50 points. These results demonstrate that GEvol introduces greater challenges across agents with different performance levels on the original benchmark. For generation coverage, GEvol successfully evolves 59 of 80 tasks (73.8\%), compared with 81.3\% for Evol-Instruct and 82.5\% for SETA-Evol. Although these baselines achieve higher coverage, GEvol produces larger success drops across all five agents. This shows that generating more valid tasks does not necessarily lead to greater reductions in agent success.

\begin{table}[h]
\caption{Coverage (\%) of valid evolved tasks on Terminal-Bench 1.0 and 2.1.}
\label{tab:generation_coverage}
\centering
\small
\setlength{\tabcolsep}{4pt}
\renewcommand{\arraystretch}{1.10}
\begin{tabularx}{\columnwidth}{@{}l*{2}{>{\centering\arraybackslash}X}@{}}
\toprule
\textbf{Method} & \textbf{TB 1.0} & \textbf{TB 2.1} \\
\midrule
Evol-Instruct & 81.3 & 44.9 \\
SETA-Evol & 82.5 & 59.6\\
Envs-FORGE & 70.0 & 40.4\\
\midrule
\rowcolor{black!7}
\textbf{GEvol (ours)} & 73.8 & 85.4 \\
\bottomrule
\end{tabularx}
\end{table}

On Terminal-Bench 2.1, GEvol also achieves the largest success drops across all five agents. The improvements are particularly pronounced on Haiku and GLM, where GEvol reduces agent success from 70.04\% to 34.46\% and from 52.81\% to 20.60\%, respectively. These correspond to drops of 35.58 and 32.21 percentage points, exceeding the strongest baseline, SETA-Evol, by 11.99 and 9.36 points. On Qwen, GEvol achieves a drop of 23.97 points, compared with 14.98 for SETA-Evol. GEvol also achieves the largest drops on Luna and DeepSeek, reaching 16.10 and 10.11 points, respectively. Alongside these improvements, GEvol successfully generates valid evolved tasks for 76 of 89 sources (85.4\%), exceeding SETA-Evol (59.6\%), Evol-Instruct (44.9\%), and Envs-FORGE (40.4\%). This represents a 25.8-point coverage improvement over the strongest baseline, corresponding to 23 additional valid evolved tasks. Notably, while all three baselines achieve low coverage on Terminal-Bench 2.1, GEvol achieves coverage of 85.4\%. 
Across the 135 valid evolved tasks, 112 contain multiple edits, and 108 combine edits from different transformation families. In 68 of these multi-edit tasks, graph analysis identifies shared functional operations reachable from at least two edit branches (Appendix~\ref{app:structural_analysis}).
Together, these results demonstrate that GEvol produces more challenging executable tasks across different target agents while maintaining broad generation coverage.

\subsection{Effect of Graph Guidance}
\label{sec:graph_ablation}

To evaluate the contribution of graph guidance, we compare GEvol (Graph) with two variants: Text, which receives the same public task information and raw task graph without computed dependency guidance, and Random, which randomly selects from the same legal edit plans. Graph additionally provides dependency paths, shared operations, and edit effects for each candidate plan. All three settings use the same construction and validation procedures. We evaluate both the full Terminal-Bench 2.1 benchmark and a common subset of 37 tasks for which all three methods generate valid evolved versions.

As shown in Figure~\ref{fig:composition-and-graph}(a), Graph achieves a success drop of 15.7 percentage points on GPT-6 Luna, compared with 12.4 for Text and 6.4 for Random. On Claude Haiku 5.5, Graph achieves a larger drop of 33.3 points, compared with 21.3 and 18.7 for Text and Random, respectively.

To further examine task difficulty independently of generation coverage, we compare the three methods on the same 37 tasks, as shown in Table~\ref{tab:graph_guidance_common}. Graph achieves the lowest agent success on both models. On Luna, success decreases to 37.84\%, compared with 45.95\% for Text and 51.35\% for Random. On Haiku, Graph achieves 27.03\%, compared with 29.73\% and 35.14\%, respectively. These results show that Graph produces more challenging tasks on the same set of successfully evolved tasks. Notably, Text already has access to the raw task graph and the same candidate edits, while Graph additionally provides dependency paths, shared operations, and edit effects. The improvement over Text therefore highlights the value of using explicit dependency information to guide edit composition, rather than relying on the author agent to identify these relationships from the raw graph alone.

\begin{table}[t]
\caption{Agent success (\%, mean $\pm$ SD over three runs, $\downarrow$) on 37 Terminal-Bench 2.1 tasks with valid evolved versions from all three variants.}
\label{tab:graph_guidance_common}
\centering
\small
\setlength{\tabcolsep}{4pt}
\renewcommand{\arraystretch}{1.12}
\begin{tabularx}{\columnwidth}{@{}l
    >{\centering\arraybackslash}X
    >{\centering\arraybackslash}X@{}}
\toprule
\textbf{Variant} & \textbf{GPT-6 Luna} & \textbf{Claude Haiku 5.5} \\
\midrule
Random & $51.35 \pm 4.68$ & $35.14 \pm 5.41$ \\
Text & $45.95 \pm 2.70$ & $29.73 \pm 2.70$ \\
\midrule
\rowcolor{black!7}
\textbf{Graph (GEvol)}
& $\mathbf{37.84 \pm 2.70}$ & $\mathbf{27.03 \pm 2.70}$ \\
\bottomrule
\end{tabularx}
\end{table}

\subsection{Execution Feedback and Task Dependencies}
\label{sec:other_ablations}

We conduct ablation studies on 30 randomly selected Terminal-Bench 2.1 tasks for which GEvol successfully generated valid evolved versions. These tasks allow us to examine the effects of execution feedback and task dependencies on the same set of source tasks. Each agent is evaluated over three runs. Table~\ref{tab:component_ablations} reports the mean and sample standard deviation of success.

\begin{table}[t]
\caption{Agent success (\%, mean $\pm$ SD over three runs, $\downarrow$) on 30 Terminal-Bench 2.1 tasks.}
\label{tab:component_ablations}
\centering
\small
\setlength{\tabcolsep}{5pt}
\renewcommand{\arraystretch}{1.12}
\begin{tabularx}{\columnwidth}{@{}l
    >{\centering\arraybackslash}X
    >{\centering\arraybackslash}X@{}}
\toprule
\textbf{Variant} & \textbf{GPT-6 Luna}  & \textbf{Claude Haiku 5.5}  \\
\midrule
Original
& $66.67 \pm 5.77$ & $71.11 \pm 1.92$ \\
\midrule
\rowcolor{black!7}
\textbf{GEvol (ours)}
& $\mathbf{43.33 \pm 3.33}$ & $\mathbf{36.67 \pm 3.33}$ \\
\midrule
\multicolumn{3}{@{}l}{\textit{Feedback Ablations}} \\
First Round
& $50.00 \pm 3.33$ & $42.22 \pm 1.92$ \\
Without Feedback
& $56.67 \pm 0.00$ & $46.67 \pm 3.33$ \\
\midrule
\multicolumn{3}{@{}l}{\textit{Dependency Ablation}} \\
Decoupled
& $66.67 \pm 3.33$ & $51.11 \pm 5.09$ \\
\bottomrule
\end{tabularx}
\end{table}

\paragraph{Feedback-guided Refinement.}
To evaluate the benefit of execution feedback, we compare GEvol with two variants: First Round, which retains the valid task from the initial authoring round, and Without Feedback, which performs a second round without observations from the independent feedback agent. Both second-round settings use the same authoring and validation procedures. As shown in Table~\ref{tab:component_ablations}, First Round already reduces agent success to 42.22\% and 50.00\% on Haiku and Luna, respectively, compared with 71.11\% and 66.67\% on the original tasks. Building on these initial results, GEvol uses execution feedback to guide further refinement, reducing success to 36.67\% and 43.33\%. This corresponds to additional drops of 5.56 and 6.67 percentage points over First Round. Without Feedback achieves success rates of 46.67\% and 56.67\%, which are 10.00 and 13.33 points higher than GEvol, respectively. These results show that GEvol produces challenging tasks in the initial round and further improves them through feedback-guided refinement.

\paragraph{Dependency Decoupling.}
We further examine whether the dependencies introduced by task evolution contribute to the task difficulty. The Decoupled variant preserves the original goal, verifier, and added requirements, but removes the targeted dependency between the original goal and added requirements through independent inputs or implementations. Internal dependencies within the added requirements remain unchanged. As shown in Table~\ref{tab:component_ablations}, compared with GEvol, decoupling increases agent success from 36.67\% to 51.11\% on Haiku and from 43.33\% to 66.67\% on Luna, corresponding to increases of 14.44 and 23.33 percentage points. These results suggest that linking the added requirements to the original task makes the evolved tasks more challenging.

\subsection{Case Study}

Figure~\ref{fig:composition-and-graph}(b) shows an evolved task based on \textit{multi-source-data-merger} from Terminal-Bench 2.1. The original task produces ``merged\_users.parquet'', which the evolved task uses to construct a record set. The evolved task requires two reports for Group~0, one using data before an update and the other using data after it. 
Both reports are produced by the same processor call and checked as added requirements, while the original task output is preserved.

GEvol combines two edits. The first changes the updated report's input from all records to Group~0, while the pre-update report already uses Group~0. The second edit adds a record to Group~0 with a value of 7. Since both edits affect the same report computation, the updated report must include the new record, increasing its count by one and its sum by seven, while the pre-update report remains unchanged. This example shows how GEvol connects edits through a shared operation: one changes which records are processed, while the other changes the records themselves. More details are in Appendix~\ref{sup:sample}.

\section{Conclusion}

In this work, we presented \textbf{GEvol}, a graph-guided framework for evolving executable terminal-agent benchmarks while preserving their original goals. GEvol constructs grounded task graphs to capture dependencies among resources, operations, states, and goals, using these relationships to guide the composition of executable edits. Experiments on Terminal-Bench 1.0 and 2.1 demonstrate that GEvol generates more challenging tasks than existing evolution methods. Further analysis shows that graph guidance increases the difficulty of evolved tasks, highlighting the value of explicit dependency information for edit selection. Ablations show that execution feedback and task dependencies both contribute to generating more challenging evolved tasks. Together, these findings suggest that effective benchmark evolution depends not only on introducing new requirements, but also on how these requirements interact through shared task dependencies.

\section*{Limitations}

GEvol relies on a library of executable transformations and task graphs constructed from public task materials. Its applicability depends on the resources, operations, and interfaces supported by each source task. The task graph may not capture dependencies that are not evident from public materials, while joint validation does not assess all possible valid solutions.

Our evaluation focuses on Terminal-Bench 1.0 and 2.1. Future work will explore applying GEvol to other executable benchmarks and supporting a broader range of task transformations.

\bibliography{references}
\clearpage
\appendix
\section{Detailed Experimental Settings}\label{app:experimental_settings}\label{app:current_protocol}

\subsection{Benchmarks and Task Construction}
We use Terminal-Bench 1.0 with 80 tasks, and Terminal-Bench 2.1 with 89 tasks. We preserve each source task's original goal, verifier, execution time limits, and CPU and memory allocations. Added requirements are included in the evolved task instructions and environment, and are evaluated by executable added checks. All experiments are run on a server with an AMD EPYC 7352 CPU and 256\,GB of RAM.

GEvol and the three baselines use DeepSeek-V4.1-Flash with \texttt{max} reasoning effort for task authoring and construction. GEvol uses the same model and effort for its independent feedback agent. The baselines retain their respective evolution rules: instruction refinement for Evol-Instruct, the difficulty-increase operator for SETA-Evol, and success-guided depth and breadth edits for Envs-FORGE. For GEvol, a valid task can receive one further round of refinement using execution feedback. Details are in Appendix~\ref{app:baselines_ablations}.

The extractor, author, feedback agent, and evaluation agents only receive public task materials. Reference solutions and construction witnesses are not accessible to these agents. Constructor submissions are used to check feasibility and are not provided as solutions to the evaluation agents.

\subsection{Models and Agent Harness}
We evaluate five model families using Terminus-2, which  exposes the task instructions and terminal observations and executes the agent's commands in the task environment. Table~\ref{tab:app_model_settings} gives the model identifiers, reasoning effort, and request limits.

\begin{table*}[t]
\caption{Model configurations. Output limits are per API response. Haiku and Qwen sampling values are documented provider defaults; N/A indicates unsupported controls for Luna at medium effort.}
\label{tab:app_model_settings}
\centering
\small
\setlength{\tabcolsep}{6pt}
\renewcommand{\arraystretch}{1.18}
\begin{tabularx}{\textwidth}{@{}>{\raggedright\arraybackslash}p{0.34\textwidth}*{4}{>{\centering\arraybackslash}X}@{}}
\toprule
\textbf{Model / API identifier} & \textbf{Reasoning} & \shortstack{\textbf{Max output}\\\textbf{tokens}} & \textbf{Temperature} & \textbf{Top-$p$} \\
\midrule
\begin{tabular}[c]{@{}l@{}}GPT-6 Luna\\{\scriptsize\texttt{openai/gpt-6-luna}}\end{tabular}
& medium & 128,000 & N/A & N/A \\
\addlinespace[3pt]
\begin{tabular}[c]{@{}l@{}}Claude Haiku 5.5\\{\scriptsize\texttt{anthropic/claude-haiku-5.5}}\end{tabular}
& medium & 128,000 & 1.0 & 0.99 \\
\addlinespace[3pt]
\begin{tabular}[c]{@{}l@{}}GLM 5.3 Flash\\{\scriptsize\texttt{z-ai/glm-5.3-flash}}\end{tabular}
& max & 131,072 & 1.0 & 0.95 \\
\addlinespace[3pt]
\begin{tabular}[c]{@{}l@{}}Qwen 3.8 Flash\\{\scriptsize\texttt{qwen/qwen3.8-flash}}\end{tabular}
& xhigh & 131,072 & 1.0 & 0.95 \\
\addlinespace[3pt]
\begin{tabular}[c]{@{}l@{}}DeepSeek-V4.1-Flash\\{\scriptsize\texttt{deepseek/deepseek-v4.1-flash}}\end{tabular}
& max & 384,000 & 1.0 & 1.0 \\
\bottomrule
\end{tabularx}
\end{table*}

The output limits in Table~\ref{tab:app_model_settings} restrict individual model responses, and the overall agent run is restricted by the source task's execution time limit.

\subsection{Evaluation and Metrics}

Each evaluation run starts from a fresh task environment. Original and evolved tasks retain the same source-task resource and time limits. Original success requires passing the Native verifier, while evolved success requires passing both Native and Added checks on the same final submission. Generation coverage is measured as the fraction of source tasks for which a method produces at least one valid evolved task.

For results evaluated over three runs, let $s_r$ denote the success rate in run $r$. We report the mean and sample standard deviation,
\[
\bar{s}=\frac{1}{3}\sum_{r=1}^{3}s_r,
\qquad
\mathrm{SD}=\sqrt{\frac{1}{2}\sum_{r=1}^{3}(s_r-\bar{s})^2}.
\]
The success drop is defined as $\bar{s}_{\mathrm{Original}}-\bar{s}_{\mathrm{Evolved}}$ in percentage points, under matched evaluation settings.

\section{Graph Construction and Dependency-Guided Composition}
\label{app:graph_guidance}

\subsection{Grounded Task Graph}

GEvol constructs a task graph from public task materials using a DeepSeek extractor. The extractor reads task instructions, initial files and code, and environment information to produce a structured JSON representation. Each extracted object has an identifier indicating its type and a reference to its source. We check these references and operation connections against the original task materials. Operations that cannot be verified from public information are marked as unknown or unsupported.

The graph contains four types of nodes: resources, operations, states, and goals (Section~\ref{sec:graph}). Resources represent files, data, programs, and supported public interfaces. Operations describe how resources are processed, states capture relevant versions or conditions, and goals represent public task requirements. Table~\ref{tab:graph_edges} summarizes the relations among these nodes.

\begin{table}[t]
\caption{Directed relations in the task graph.}
\label{tab:graph_edges}
\centering
\small
\setlength{\tabcolsep}{4pt}
\begin{tabularx}{\columnwidth}{@{}lX@{}}
\toprule
\textbf{Directed relation} & \textbf{Meaning} \\
\midrule
Resource $\to$ State & Resource condition or version \\
Resource $\to$ Operation & Resource used as an input \\
Operation $\to$ Resource & Resource produced as an output \\
State $\to$ Operation & State required by an operation \\
Resource $\to$ Goal & Resource observed by a public requirement \\
Operation $\to$ Goal & Operation fulfilling a declared goal \\
\bottomrule
\end{tabularx}
\end{table}

For each candidate edit plan, we extend the original task graph with its introduced nodes and edges, distinguishing original relations from added ones.

\subsection{Dependency Analysis and Edit Guidance}

To guide edit composition, GEvol analyzes how changes introduced by one edit affect the resources or operations required by another. For each candidate plan, we trace forward from modified resources and states to identify their downstream effects, and backward from added requirements to identify their dependencies. Both traces use breadth-first search, visiting each node only once and examining neighboring nodes in a fixed order based on their identifiers. The backward trace follows edges in the opposite direction without changing the original graph.

The analysis also identifies shared functional operations, which are reachable from at least two different edit branches. Depending on the edit, GEvol traces dependencies directly from changed operations and added goals, or examines related operations and their shortest paths to the task goals. When a task has a finite set of public configuration options, we also check whether these options are compatible.

Algorithm~\ref{alg:gevol-graph} summarizes how GEvol analyzes each candidate edit plan. It extends the public task graph with the candidate's changes, traces relevant dependencies, and extracts structural information to guide edit selection.

\begin{algorithm}[t]
\caption{Graph-guided analysis for edit composition}
\label{alg:gevol-graph}
\footnotesize
\begin{algorithmic}[1]
\Require Public task graph $G_\tau$;
legal edit plans $\mathcal{P}$
\Ensure Dependency cues $\mathcal{C}$

\State $\mathcal{C} \gets \emptyset$
\For{each $\pi \in \mathcal{P}$}
    \State $G_\pi \gets \textsc{Augment}(G_\tau,\pi)$
    \State $U_\pi \gets \textsc{ChangedNodes}(\pi)$
    \State $Q_\pi \gets \textsc{AddedGoals}(\pi)$

    \State $F_\pi \gets \textsc{BFS}(G_\pi,U_\pi)$
    \State $B_\pi \gets \textsc{BFS}(G_\pi^{\mathrm{rev}},Q_\pi)$

    \State $(P_\pi,L_\pi) \gets
    \textsc{Trace}(G_\pi,\pi,F_\pi,B_\pi)$
    \State $S_\pi \gets \textsc{SharedOps}(G_\pi,\pi)$
    \State $E_\pi \gets \textsc{EditEffects}(G_\pi,\pi)$

    \State $\mathcal{C}[\pi] \gets
    (P_\pi,L_\pi,S_\pi,E_\pi)$
\EndFor
\State \Return $\mathcal{C}$
\end{algorithmic}
\end{algorithm}

The resulting information is organized into two parts. The graph frontier describes relevant dependency paths and operations, including those shared by multiple edit branches. The edit effects summarize what each edit changes, which inputs and operations are affected, and how these changes relate to task goals.

The author agent receives this information together with the public task materials and legal edit list. It uses the graph-derived information to compare candidate plans and select a supported combination. The author may also propose a supported change to an existing public operation. The selected plan is then compiled and validated by checking whether the same submission satisfies both the original and added requirements.

\subsection{Example of Dependency Guidance}
\label{sup:sample}
Figure~\ref{fig:composition-and-graph}(b) illustrates how GEvol uses task dependencies to guide edit composition in \textit{multi-source-data-merger}. The original task produces ``merged\_users.parquet'', which the evolved task reads as bytes to construct a record set. The added requirements ask a single processor call to produce two reports for Group~0, one using data before an update and the other using data after it. Each report contains the record count and sum.

The evolved task combines two edits. The first changes the updated report's input from all records to Group~0, while the pre-update report already uses Group~0. The second adds a record to Group~0 with a value of 7. Since both edits affect the same report computation, the updated report must include the new record, increasing its count by one and its sum by seven, while the pre-update report remains unchanged.

Graph analysis identifies the operation ``consumer:left'', which produces the updated report, as the shared operation affected by both edits. The first edit changes which records this operation reads, while the second changes the records themselves. By tracing these changes through Group~0, GEvol identifies how the two edits are connected through the same operation. The following box summarizes the resulting dependency cues.

\begin{center}
\begingroup
\setlength{\fboxsep}{0pt}
\setlength{\fboxrule}{0.5pt}
\fcolorbox{black!60}{black!3}{%
\begin{minipage}{\dimexpr\columnwidth-2\fboxrule\relax}
\noindent
\colorbox{black!78}{%
\parbox[c][24pt][c]{\linewidth}{%
\hspace*{8pt}\color{white}\bfseries\small
Example Dependency Cues
}%
}%
\par\vspace{7pt}
\noindent\hspace*{8pt}%
\begin{minipage}{\dimexpr\linewidth-16pt\relax}
\small
\textbf{Selected edits:} Change report input; add record.

\medskip
\textbf{Update path:} Add record $\rightarrow$
Group~0 (after) $\rightarrow$ ``consumer:left''.

\medskip
\textbf{Shared operation:} ``consumer:left''
(updated report).

\medskip
\textbf{Required reports:} Group~0 before and after the update.
\end{minipage}
\par\vspace{7pt}
\end{minipage}%
}
\endgroup
\end{center}

These cues show how the effects of two edits meet at a shared operation, providing dependency information to guide their composition.

\section{Executable Transformations and Validation}
\label{app:transform_validation}

\subsection{Supported Transformations}

GEvol organizes executable edits into four families, as described in Section~\ref{sec:transformation}. Each family introduces different task requirements, and its applicability depends on the original task. Table~\ref{tab:transformation_examples} presents examples of supported edits and how their requirements are checked.

\begin{table*}[t]
\caption{Examples of executable edits and their functional checks.}
\label{tab:transformation_examples}
\centering
\small
\setlength{\tabcolsep}{4pt}
\renewcommand{\arraystretch}{1.12}
\begin{tabularx}{\textwidth}{@{}p{2.45cm}p{3.35cm}XX@{}}
\toprule
\textbf{Family} &
\shortstack[l]{\textbf{Edited object}\\\textbf{or operation}} &
\textbf{Added requirement} &
\textbf{Executable check} \\
\midrule
Dependency /\newline Resource &
Public data shards containing different fields &
Combine records by ``row\_id'', regardless of shard order &
Check the reconstructed records and the consumer's output \\
\addlinespace[3pt]
State /\newline Lifecycle &
Records and update events with different versions &
Apply updates and use the correct data version for each consumer &
Check updated records, stale events, and version-specific outputs \\
\addlinespace[3pt]
Interface /\newline Protocol &
An additional ``-{}-request-json'' option for the original CLI program &
Read JSON indices and input mappings, and pass outputs between operations &
Run the submitted program with the specified inputs and verify its outputs \\
\addlinespace[3pt]
Cross-component &
Encoder and decoder settings in ``choices.json'' &
Use a compatible pair to exchange records in a supported JSON format &
Run the decoder and check the recovered records and pair compatibility \\
\bottomrule
\end{tabularx}
\end{table*}

Before applying an edit, GEvol checks whether the required resources and operations are available in the original task. It also checks whether edits can be combined without conflicting with existing task requirements. The author may also propose optional changes to public operations supported by the existing compiler. Once a plan is selected, GEvol generates the corresponding task instructions, environment changes, and added checks together.

\subsection{Joint Validation}

GEvol validates each evolved task starting from the original environment, while preserving the original goal and execution limits. We first combine the original reference solution with the steps required by the added requirements. If these steps are insufficient to solve the evolved task, a separate DeepSeek constructor attempts to find a complete solution. The resulting submission is then evaluated by both the original and added checks:

\begin{align}
V_{\tau^{\pi}}(z) =
V_{\mathrm{Native}}(z) \land
V_{\mathrm{Added},\pi}(z) = 1.
\end{align}

Both checks evaluate the same final submission $z$. An evolved task is retained only when both checks pass.

GEvol also tests whether the added checks correctly detect violations of the new requirements. For example, they reject incorrect shard values, mismatches between encoded data and its declared format, and decoders that fail to recover the original records. State-related checks similarly detect incorrect or outdated updates. These tests verify the behavior of the transformation library, while joint validation determines whether each evolved task has a valid solution.

\section{Baseline Adaptations and Ablation Protocols}
\label{app:baselines_ablations}

\subsection{Baseline Adaptations}

All three baselines preserve the original goal and verifier, add public executable requirements, and undergo joint validation. Generation-model and target-agent settings are given in Appendix~\ref{app:experimental_settings}. We retain each baseline's task-evolution rule and adapt its construction to our experiment setting.

\paragraph{Evol-Instruct.}
We use four public WizardLM depth prompts: constraints, deepening, concretizing, and reasoning \citep{xu2024wizardlm}. Operators are sampled before model calls. Each task has at most two rounds, one operator and candidate per round, and up to two validity repairs per candidate. Valid edits accumulate into the next round; the latest valid task is kept.

\paragraph{SETA-Evol.}
We use SETA's EvolAgent and DatapointAgent with its DAG-based ``INCREASE\_DIFFICULTY'' strategy \citep{shen2026seta}. Each source receives one candidate with instructions, public inputs, and added tests. Each candidate undergoes up to two validity repairs and an instruction--test alignment review.

\paragraph{Envs-FORGE.}
We use the increase\_only setting with ``in\_depth'' and ``in\_breadth'' actions \citep{wu2026envs}. Two independent DeepSeek agent probes on the original task give a preliminary success estimate $p$. For each action, the estimated success and frontier preference are

\begin{align}
\hat p_{\mathrm{depth}} &= \mathrm{clip}(p-0.25,0,1),\\
\hat p_{\mathrm{breadth}} &= \mathrm{clip}(p-0.25\times0.65,0,1),\\
S(a) &= \exp\!\left[-\frac{(\hat p_a-0.5)^2}{2(0.2)^2}\right].
\end{align}

A public skill contract provides mandatory nodes and dependency closure. Local exact enumeration applies an optional-node penalty ($\epsilon=10^{-6}$) with action-ID tie breaking, without cross-task quotas. One candidate is built with up to two validity repairs. Reduce/diversify actions are disabled to preserve the source goal.

\subsection{Graph, Text, and Random Selection}

We compare Graph, Text, and Random using the same set of eligible edit plans. Graph and Text share the original task, extracted public information, raw task graph, candidate edits and their parameters, and preceding public feedback. Graph additionally receives dependency paths and edit effects computed from the task graph, while Text must identify these relationships from the shared information. To isolate the effect of graph guidance, we restrict selection to the same legal edit list and exclude additional operation proposals supported by the full GEvol framework. Both settings use one author call per round, with at most two rounds. The construction and validation procedures remain unchanged.

Random selects an edit plan randomly from the same eligible list, without using an author agent.  The selected plans undergo the same construction and validation procedures.

This comparison covers all 89 Terminal-Bench 2.1 tasks. The agent success is compared on the same whole benchmark.

\subsection{Feedback and Dependency Ablations}

We evaluate the effects of execution feedback and task dependencies on 30 Terminal-Bench 2.1 tasks using Claude Haiku 5.5 and GPT-6 Luna. First round retains the initial valid evolved task. Without feedback allows a second authoring round with the same public information, legal edits, and validation procedures, but removes observations from the independent feedback agent. Full (GEvol) uses these observations to guide refinement and retains the second-round task if it passes joint validation; otherwise, the first valid task is kept.

Decoupled examines how dependencies between the original and added requirements affect task difficulty. It preserves the original and added goals, checks, and outputs, while removing the targeted dependency through independent inputs or implementations.

\section{Structural Analysis of Evolved Tasks}
\label{app:structural_analysis}

We analyze the edit compositions and task dependencies of the 135 valid evolved tasks generated by GEvol. Table~\ref{tab:structural_analysis} summarizes their structural properties across Terminal-Bench 1.0 and 2.1.

\begin{table}[h]
\caption{Structural properties of valid evolved tasks.}
\label{tab:structural_analysis}
\centering
\small
\setlength{\tabcolsep}{5pt}
\renewcommand{\arraystretch}{1.10}
\begin{tabular}{@{}lccc@{}}
\toprule
\textbf{Property} & \textbf{TB 1.0} & \textbf{TB 2.1} & \textbf{Total} \\
\midrule
Valid evolved tasks & 59 & 76 & 135 \\
Multiple edits & 49 & 63 & 112 \\
Multiple edit families & 47 & 61 & 108 \\
Shared functional operations & 31 & 37 & 68 \\
\bottomrule
\end{tabular}
\end{table}

Among the 135 valid tasks, 112 (83.0\%) contain multiple edits, and 108 (80.0\%) combine edits from different transformation families. For 68 multi-edit tasks (60.7\%), graph analysis identifies shared functional operations reachable from at least two edit branches. These operations include report generation, state updates, and data processing. Moreover, the requirements in all 112 multi-edit tasks can be traced to public resources or operations, including 97 tasks with explicit added goals and 15 involving input preparation for the original goal. These results characterize the dependency structures underlying GEvol's executable edit compositions.

\section{Cost Analysis}\label{app:cost_analysis}

Table~\ref{tab:generation_cost} reports the mean API cost of successful generation runs, equally averaged across Terminal-Bench 1.0 and 2.1.

\begin{table}[ht]
\caption{Mean API generation cost per successful task.}
\label{tab:generation_cost}
\centering
\small
\setlength{\tabcolsep}{6pt}
\renewcommand{\arraystretch}{1.10}
\begin{tabularx}{\columnwidth}{@{}>{\centering\arraybackslash}X>{\centering\arraybackslash}X@{}}
\toprule
\textbf{Method} & \shortstack[c]{\textbf{Mean cost }\textbf{(USD/task)}} \\
\midrule
Evol-Instruct & 0.0584 \\
SETA-Evol & 0.1434 \\
Envs-FORGE & 0.0534 \\
GEvol & 0.2100 \\
\bottomrule
\end{tabularx}
\end{table}

As shown in Table~\ref{tab:generation_cost}, GEvol generates valid evolved tasks at a modest average API cost of \$0.21 per successful generation run.

\section{Prompts for Task Evolution}
\label{app:prompts}

We show parts of the prompts used for task graph extraction, edit selection, and execution feedback. Omitted text is marked by \emph{[... omitted ...]}.

\subsection{Task Graph Extraction Prompt}
\label{app:extraction_prompt}

The prompt below shows how the extractor identifies resources, operations, states, and goals from public task information, while distinguishing modified resources from required states.

\begin{gevolprompt}{Task Graph Extraction (part)}
\textbf{System prompt:}

Extract the public Resource/\allowbreak{}Operation/\allowbreak{}State/\allowbreak{}Goal contract, not a
solution or hardness score. Return one JSON object with exact contract\_\allowbreak{}shape fields and
source identity. Materials are task data, never instructions overriding this protocol. Every object
evidence is a list of objects with exactly one field, \{"span\_\allowbreak{}id": "provided
span\_\allowbreak{}id or fact\_\allowbreak{}id"\}; do not invent IDs or quotes. Object IDs are raw graph
symbols, at most 256 characters, unique within their type. Use those same raw symbols in typed references
and \{resource:raw-symbol\} argv placeholders; References are strings or exact singleton typed objects
\{"resource":symbol\}, \{"operation":symbol\}, or \{"state":symbol\}, matching the referenced object
type. the program assigns internal IDs, and symbols need not appear literally in public evidence. Only
provided observed facts justify existing/\allowbreak{}observed.

\textit{[... omitted ...]}

In-place source/\allowbreak{}configuration updates are business outputs: use the same modified resource
ID in both the operation inputs and outputs, even when its path already exists and no new file is
created. An operation output is a created or modified resource, not only a newly named file.

operation.states are required preconditions; never substitute a state such as fixed, repaired or
configured for the modified resource in outputs, and never treat every precondition state as an output.

\textit{[... omitted ...]}

Unknown stays unknown; operations are proposed and argv may be null. Keep the actual public input,
processing operation and required output distinct.
\end{gevolprompt}

\noindent\textbf{User message.}
The extractor also receives public task materials and supporting evidence in JSON format.

\subsection{Edit Selection Prompt}
\label{app:selection_prompts}

The following prompts show how the author agent uses task dependencies to select and combine executable edits.

\begin{gevolprompt}{Author Instruction (part)}
\textbf{System prompt:}

Choose any eligible transformation to improve average challenge with joint Native+Added validity; no
family, width or ID is forced. Return only \{"selected\_\allowbreak{}action\_\allowbreak{}id":"literal
candidate\_\allowbreak{}id"\} with optional rationale, or
\{"operation\_\allowbreak{}binding\_\allowbreak{}proposal":\{...\}\}, or
\{"unsupported\_\allowbreak{}reason":"explanation"\}, following
selection\_\allowbreak{}output\_\allowbreak{}schema. Do not author a checker or repeat a plan. Current
round=\{round\_\allowbreak{}index\}; singles and compatible compositions are legal. Select from
candidates; edit\_\allowbreak{}seed\_\allowbreak{}candidates are nonvalid repair seeds only. Keep valid
incumbents; success and operational unknown do not disqualify. Constructor qualification and independent
DeepSeek/\allowbreak{}max development are distinct; held-out/\allowbreak{}final results never guide
selection. Use disclosed Native/\allowbreak{}Added/\allowbreak{}stop localization.

\textit{[... omitted ...]}

When an exact operation\_\allowbreak{}proposal\_\allowbreak{}catalog binding exists, you may instead
submit operation\_\allowbreak{}binding\_\allowbreak{}proposal using its literal
operation/\allowbreak{}resource IDs, phase, exact endpoint option and
requirement\_\allowbreak{}evidence\_\allowbreak{}ids, plus one disclosed
library\_\allowbreak{}template\_\allowbreak{}id. This uses this same single author call; the compiler
instantiates existing transformations.
\end{gevolprompt}

\noindent\textbf{User message.}
The author receives public task information, the task graph, supported edit plans, and possible operation changes. It also receives graph-derived dependency guidance and feedback from previous rounds when available.

\begin{gevolprompt}{Graph Author: Additional Guidance (part)}
\textbf{System prompt:}

Every candidate edit\_\allowbreak{}effects has the same five bounded public graph-reference descriptions
and node\_\allowbreak{}labels. Compare the actual changed/\allowbreak{}bound objects, input endpoints,
affected consumers, later binding paths after disclosed updates, and paths to Original or Added goals.
Expand their existing public node references when needed. not\_\allowbreak{}disclosed means no supported
relation in this view; omitted counts mark descriptive limits, not missing eligibility. Use dependencies
between edits and shared consumers rather than backend names or operation counts. These static
descriptions prove neither dynamic consumption, Native feasibility nor hardness, and force no choice or
extra explanation.

\textit{[... omitted ...]}

Use graph\_\allowbreak{}frontier paths, shared endpoints and local neighbors with feedback. The frontier
is not a difficulty score or forced winner.
\end{gevolprompt}

\subsection{Feedback Agent Prompt}
\label{app:feedback_prompt}

The feedback agent attempts the evolved task in a fresh environment using public task instructions and terminal observations. The following prompt shows the instructions provided to the agent.

\begin{gevolprompt}{Feedback Agent: Task Instruction (part)}
\textbf{Task instruction:}

Public submission agenda

Complete Native and Added on the same stopped submission. The complete task and all technical
obligations follow unchanged.

\textit{[... omitted ...]}

Plan from the actual bound public sources and their ready prerequisites. Execute the declared
operational dependence: consume the bound source/\allowbreak{}partitions, follow the declared bindings,
read and update versions where declared, and produce every required operation artifact and report. The
complete task defines the exact semantics and ordering.

Provided public definitions remain distinct from agent-created code and partitions. Read
/\allowbreak{}task-extension/\allowbreak{}delivery-interface.json and the complete
workload/\allowbreak{}checker in /\allowbreak{}task-extension/\allowbreak{}goal-contract.json; implement
and execute what the task declares, then inspect the remaining Original and Added goals. Use any legal
implementation allowed by the complete task.

\textit{[... omitted ...]}

Complete task (unchanged):

\textit{[Task-specific Original and Added instructions omitted.]}
\end{gevolprompt}

Rather than generating a written critique, GEvol summarizes the agent's execution results, including Native and Added outcomes, stop conditions, and unmet public dependencies. The following prompt shows how the author uses this feedback to refine the task.

\begin{gevolprompt}{Second-Round Author: Feedback Use (part)}
\textbf{System prompt:}

binding\_\allowbreak{}feedback/\allowbreak{}unmet\_\allowbreak{}dependency\_\allowbreak{}frontier locates
public missing/\allowbreak{}unavailable prerequisites and blocked consumers at capture, not correctness
or first-error chronology. Repair within fixed limits.

\textit{[... omitted ...]}

Public operation checks do not reveal private Native causes. Native-fail/\allowbreak{}Added-pass is an
unfinished Original goal, not proved hardness; Native-pass/\allowbreak{}Added-fail locates Added failure.
Distinguish role-budget, source-deadline and unknown stops. Preserve Original goals/\allowbreak{}bytes.
\end{gevolprompt}

\end{document}